\documentclass[letterpaper, 10 pt, conference]{ieee/ieeeconf}  

\IEEEoverridecommandlockouts                              

\title{SwapBot In The Wild: Learning Complex Robot Manipulation with Sensorized Tool-Centric End-Effectors}

\usepackage[dvipsnames]{xcolor} 
\usepackage{amssymb}
\usepackage{graphicx}
\usepackage{array}
\usepackage{amsmath,amssymb,amsfonts}
\let\labelindent\relax
\usepackage{enumitem}
\usepackage{algorithmic}
\usepackage{svg}
\usepackage{subcaption}
\usepackage{tcolorbox}
\usepackage{colortbl}
\usepackage{textcomp}
\usepackage{xcolor}
\usepackage{booktabs}
\usepackage{wrapfig}
\usepackage{caption}
 \usepackage{hyperref}
\usepackage{capt-of}       
\usepackage{cuted}         
\usepackage{booktabs,makecell,tabularx}

\renewcommand{\arraystretch}{1.2}
\author{
\textbf{Yunchu Zhang}$^{*}$,
\textbf{Yuchen Yang}$^{*}$,
\textbf{Ryan Ruihan Gao}$^{*}$,\\
\textbf{Yuxuan Miao},
\textbf{Junhan Jiao},
\textbf{Yiyue Luo}$^{\dagger}$,
\textbf{Siddhartha Srinivasa}$^{\dagger}$\\[0.25em]
{\normalfont University of Washington}\\[0.15em]
{\normalfont\small
$^{*}$Equal contribution
\qquad
$^{\dagger}$Equal advising
}
}
\begin{document}

\maketitle
\thispagestyle{empty}
\pagestyle{empty}

\begin{strip} 
\centering 
\vspace{-3.5\baselineskip} 

\includegraphics[width=0.95\textwidth]{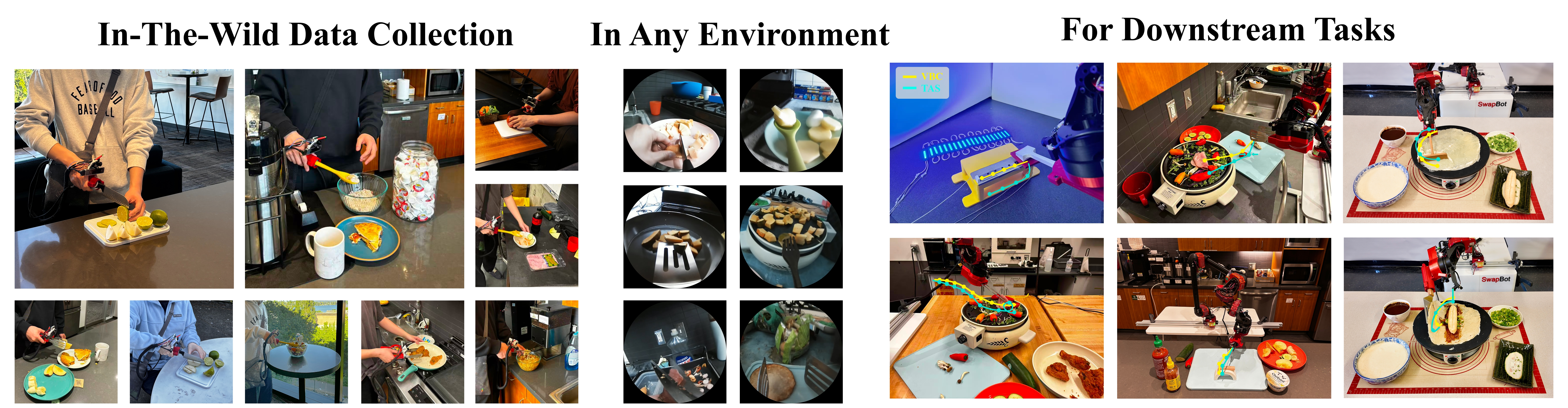} 
\captionof{figure}{
A sensorization framework for large-scale in-the-wild data collection across diverse real-world environments and manipulation tasks. The system enables flexible interaction with objects via tools, supporting data acquisition in daily environments and facilitating the learning of generalizable policies.
} \label{fig:teaser}

\vspace{-1\baselineskip} 
\end{strip}

\begin{abstract}
Complex robot manipulation in real-world tasks such as cooking, assembly, and surgery often relies on interaction through end-effectors with diverse geometries, contact modes, and actuation mechanisms. These complex and contact-rich tasks remain challenging for robots and often require learning from human demonstrations. Sensorized hand-held end-effectors provide an intuitive interface for demonstration collection and multimodal policy learning, but existing systems primarily focus on gripper-centric embodiments, leaving everyday tools with diverse geometries and actuation mechanisms less explored. In this work, we introduce a unified sensorized interface for tool-centric end-effectors, instantiated across both passive tools, such as spoons, knives, and forks, and articulated tools, such as chopsticks and tongs. Each end-effector is integrated with multimodal sensing to capture image, motion, and tactile interaction while preserving natural usability and supporting efficient, high-quality multimodal demonstration collection in unstructured environments.
We further address the limitation of pose-only action labels in existing hand-held data collection methods by introducing \textbf{Tactile-as-Action (TAS)}, which treats tactile signals as part of the action target and jointly predicts future end effector pose and tactile trajectories. A learned \textit{tactile-pose decoder} then converts tactile predictions into target positional commands for execution. Across a range of long-horizon, contact-rich manipulation tasks, TAS improves average success rate from 33$\%$ to 83$\%$ over baselines. Together, our sensorized end-effector interface and TAS algorithm offer a scalable, practical path toward robust and capable robot manipulation. Project website \href{https://personalrobotics.github.io/SwapBot-Wild/}{https://personalrobotics.github.io/SwapBot-Wild}.

\end{abstract}

\section{Introduction}

From preparing food to assembling objects, many everyday manipulation tasks rely on diverse tools to interact with the physical world. Enabling robots to perform such tasks requires reasoning about complex physical interactions in unstructured environments. Even seemingly simple activities, such as spreading batter with a spoon, flipping meat with chopsticks, or slicing sausage with a knife, require precise motion together with careful regulation of contact forces between the tool, object, and environment. Recent advances in generative models for robot control~\cite{aloha,diffusion}, particularly imitation learning methods, have shown a promising path for acquiring complex manipulation skills from demonstrations. However, collecting demonstrations for everyday tool-centric tasks remains challenging. Contact-rich activities such as cooking and assembly involve nuanced motions and fine-grained force interactions through tools, which are difficult to capture robustly and at scale through conventional robot teleoperation alone.

To address this challenge, recent work has introduced sensorized hand-held end-effectors~\cite{umi,song2020grasping,young2021visual,shafiullah2023bringing}, which reduce the embodiment gap and make demonstration collection easier. When equipped with tactile sensors, these systems can capture fine-grained contact information during real-world interactions~\cite{zhu2026touch,liu2025vitamin}. However, existing designs largely focus on fixed parallel-jaw grippers, which can limit stable and
versatile tool manipulation, particularly with articulated tools such as chopsticks and tongs.

\begin{figure*}[!ht]
    \raggedright
    \includegraphics[width=\textwidth]{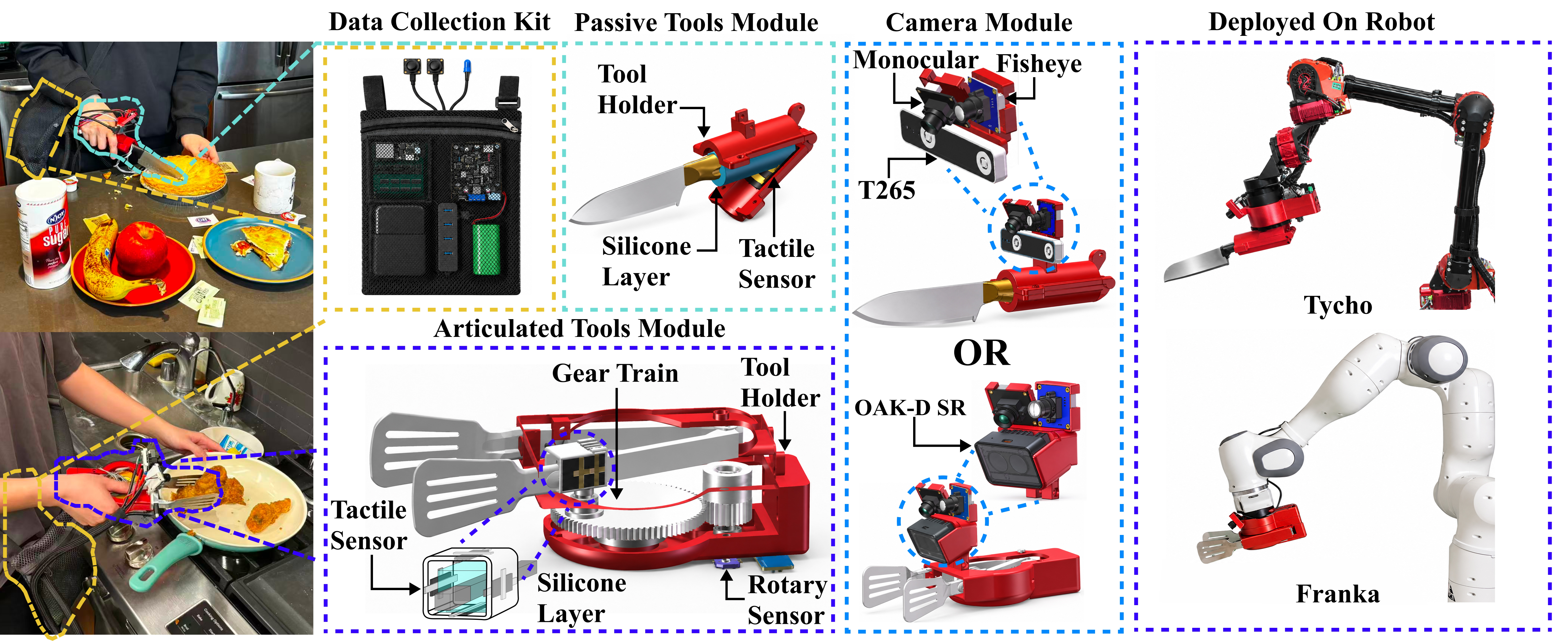}

\caption{\textbf{System overview and hardware design for tool-centric data collection.}
The system consists of a data collection kit and modular passive and articulated tools. Both tool modules share a unified sensing-ring design, with tactile nodes positioned between the inner wall of a 3D-printed enclosure and a silicone sleeve to ensure consistent contact and reliable force sensing. Articulated tools also feature a motor-driven gear mechanism for actuation. Tool pose trajectories are recorded directly using a T265 or reconstructed offline using SLAM with an OAK camera. The same tool modules can be deployed on different robots, including Tycho and Franka.}

\label{fig:system_overview}
    \label{fig:system}
\vspace{-1.3em}
\end{figure*}

How can we design a unified sensorized interface that preserves the natural usability of real-world tools while enabling scalable multimodal demonstration collection? This leaves open how to extend the same embodiment-matched data collection paradigm to a broader family of real-world tool-centric end-effectors, especially articulated ones. In this work, we instrument a set of common household tools, including passive tools such as a spoon, knife, and fork, and articulated tools such as chopsticks and tongs, with a unified multimodal sensing and mounting design. Each tool integrates tactile sensing, RGB visual sensing, and 6-DoF pose tracking through a shared fabrication and mounting process, making the system consistent across tools and extensible to new tool-centric end-effectors. By embedding sensing and mechanical structure directly into the tools, our interface captures visual information, contact, and motion at the point of interaction. Each tool serves as the robot end-effector during both human data collection and robot deployment, enabling multimodal demonstration collection across diverse tools in unstructured environments.

However, in-the-wild demonstrations usually use the recorded end-effector trajectory as the action label, creating a structural gap in non-quasi-static and forceful tasks where pose alone cannot capture the operator's force intent. For example, when pressing an object down while sliding it across a table, the recorded pose may change very little in the pressing direction, even though the applied force can vary substantially across demonstrations. Existing visuotactile policies typically use tactile signals as additional observations, giving the policy access to contact information at input time. Yet the action label still comes only from end-effector motion, leaving force intent missing from the action space. Our key insight is that tactile signals should not only serve as observations, but also as part of the action target. We infer that only a combination of positional and force space can represent the demonstrator’s intent for complex contact rich manipulation tasks. Intuitively, sliding while pressing and sliding without pressing can produce similar pose trajectories, but require different contact forces. To capture this distinction, we introduce \emph{Tactile-as-Action (TAS)}, which treats tactile feedback as part of the action target. TAS jointly predicts future trajectories of robot state and tactile measurements. A learned \emph{tactile-pose decoder} converts the predicted tactile trajectories into auxiliary position commands, which are combined with directly predicted position commands and passed to a compliance controller for execution.

Using our sensorized tool-centric end-effectors, we curate a 20-hour in-the-wild multimodal manipulation dataset with over 1.4 million visuotactile pairs and more than 7,000 demonstrations across 8 tools in indoor and outdoor environments. This dataset captures diverse tools, users, environments, and task instances, supporting visuotactile pretraining and task-specific policy learning. We evaluate TAS on long-horizon, contact-rich tool-use tasks. TAS improves success rates from 33\% to 83\% over both RGB-only and tactile-as-observation baselines, and enables qualitative behaviors that baseline policies cannot reliably perform. In summary, our contributions are:
\begin{enumerate}[leftmargin=*, label=(\arabic*), itemsep=1pt, topsep=2pt, parsep=0pt, partopsep=0pt]
    \item A low-cost sensorized interface for passive and articulated tool-centric end-effectors, together with an LLM-guided CAD adaptation pipeline for extending
    the interface to new tools.

    \item A 20-hour in-the-wild multimodal manipulation dataset collected across indoor and outdoor environments.

    \item \textbf{Tactile-as-Action (TAS)}, which jointly predicts
    end-effector actions and future tactile targets and
    translates the latter into Cartesian corrections for execution.

    \item Real-world evaluations of contact-rich tool manipulation, together with a modular robot deployment system supporting autonomous tool switching for multi-stage long-horizon tasks.
\end{enumerate}
\begin{figure*}[!ht]
    \centering
    \includegraphics[width=\textwidth]{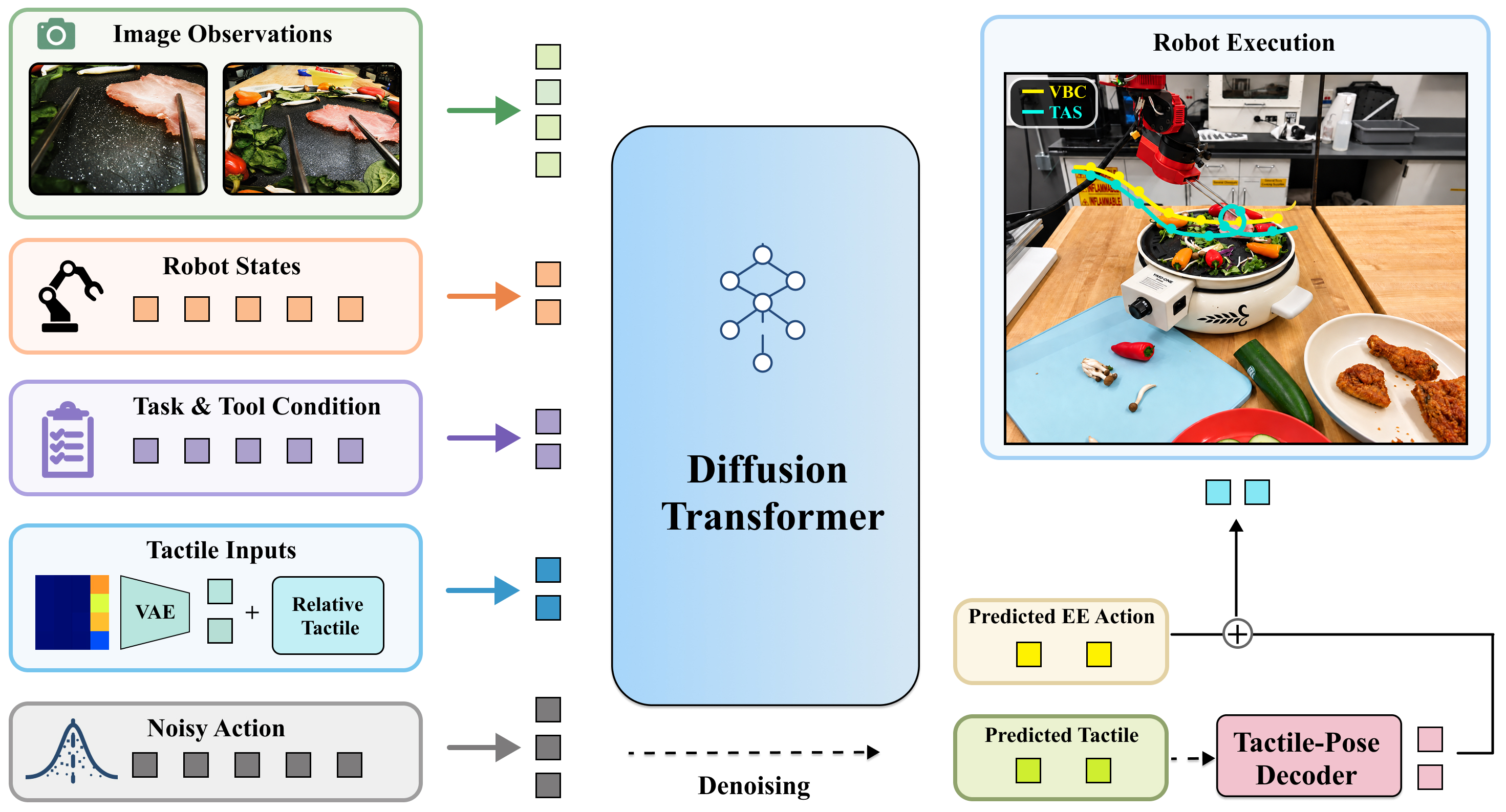}
    \caption{\textbf{TAS} takes image observations, robot states, task and tool conditions, and tactile inputs, and jointly predicts end-effector actions and future tactile signals. A tactile-pose decoder converts the predicted tactile trajectory into a target pose, which is combined with the predicted action to produce the final robot command.
}
    \label{fig:method}
\vspace{-1.3em}
\end{figure*}
\section{Related Work}
\subsection{Tactile sensing for manipulation}
Various tactile sensing mechanisms have been explored for robot manipulation to provide robots with human-like force sensing capabilities, complementing vision under occlusion and enabling nuanced contact perception \cite{huang3d, calandra2018more}. Vision-based tactile sensors, such as GelSight \cite{2017YuanGelsight} and Digit 360 \cite{lambeta2024digitizing}, use cameras beneath deformable silicone layers to transform surface deformations into high-resolution optical observations. Magnetic-based tactile sensors \cite{bhirangi2025anyskin, yin2025osmo} similarly convert mechanical deformation into changes in magnetic fields using embedded magnetometers and magnetized soft materials. While these approaches provide rich tactile feedback,
their optical or mechanical integration requirements can complicate deployment across diverse tool geometries. Resistive tactile sensors address these limitations through compact and scalable matrix-based arrays, typically consisting of two orthogonal electrode layers sandwiching a deformable resistive layer \cite{sundaram2019learning}. These sensors are low-cost, mechanically flexible, and compatible with diverse geometries and fabrication methods \cite{murphy2026wiresens, murphy2025fits}. In this work, we adopt resistive tactile sensing for its compact integration and scalability in tool-centric end-effectors.

\subsection{In-the-Wild Data Collection for policy learning}
Scalable demonstration collection is a key challenge for imitation learning in contact-rich manipulation. Recent work has explored robot-free or in-the-wild interfaces to reduce teleoperation cost and collect demonstrations in natural environments. UMI introduced a hand-held gripper for in-the-wild teaching without a robot in the loop, using relative trajectories to transfer demonstrations to robot policies~\cite{umi}. Follow-up visuotactile systems further add tactile sensing to hand-held grippers, enabling large-scale contact-rich demonstrations and multimodal policy learning~\cite{zhu2026touch,liu2025vitamin}. However, most existing interfaces remain centered on fixed gripper-like embodiments. This leaves open how to extend in-the-wild
demonstration collection to diverse everyday tools, whose geometries, contact transmission, and actuation mechanisms differ substantially. Other work employs force/torque sensing for compliant manipulation, such as ACP~\cite{hou2025adaptive}, which measures low-dimensional wrench signals rather than spatially distributed tactile responses. In contrast, we develop a unified sensorized interface for tool-centric end-effectors, covering both passive and articulated tools while preserving natural usability for in-the-wild data collection. Our system captures tactile feedback along the tool-object interaction pathway and supports transfer from human demonstrations to robot deployment. Beyond tactile observations, recent work explores future tactile prediction for representation learning~\cite{heng2025vitacformer},
world modeling~\cite{dreamtacvla2025,lou2026dreamtac}. Most closely related,
CGP ~\cite{xu2026cgp} jointly predicts robot states and tactile targets,
converting predicted contact into executable commands. Unlike CGP's robot-teleoperated dexterous manipulation setting, our work focuses on tool-centric manipulation
from in-the-wild human demonstrations. We combine a unified sensorized interface for visuotactile policy learning with a tactile-pose decoder that translates
predicted tactile targets into executable corrections, better capturing tool-mediated force intent.
\begin{figure*}[!ht]
    \centering
    \includegraphics[width=0.85\textwidth]{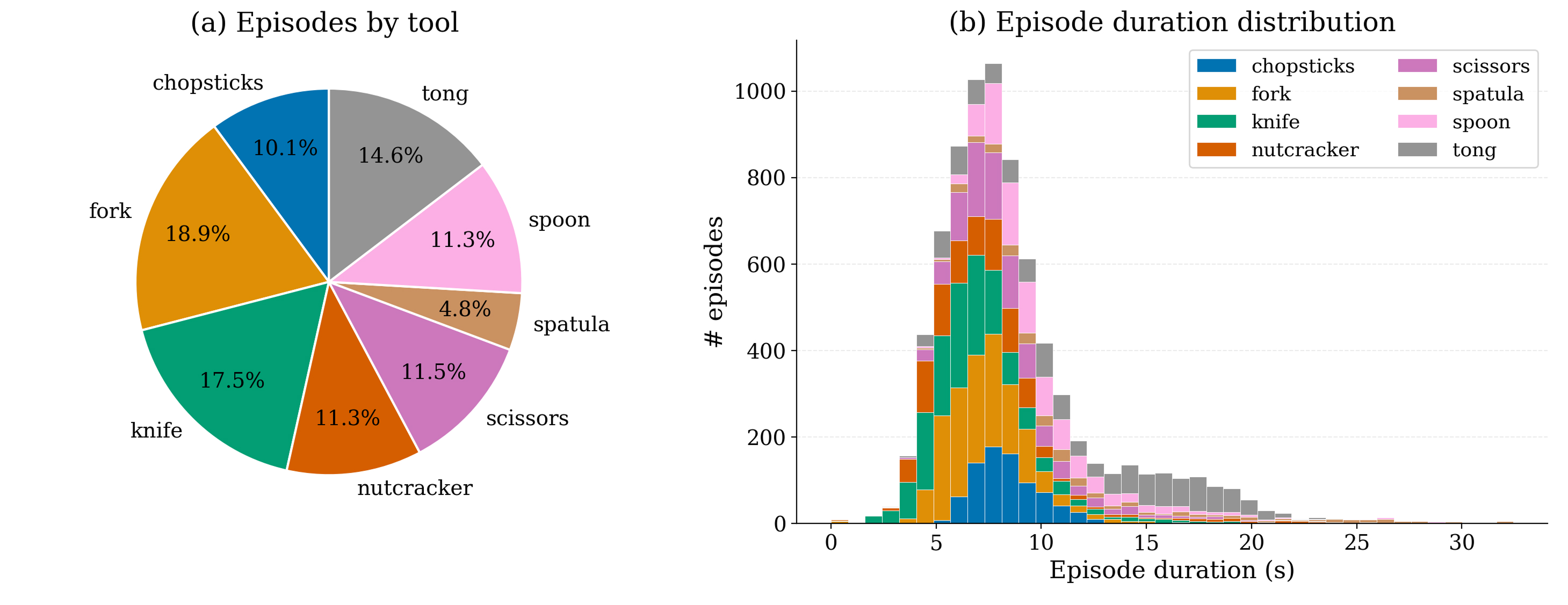}
    \caption{Dataset statistics across 8 tools, 20.4 h total. (a) Episode distribution by tool. (b) Stacked histogram of per episode duration.}
    \label{fig:data_stats}
    \vspace{-1.3em}
\end{figure*}
\section{Sensorized Visuotactile End-effectors}
Our unified sensorized interface supports high-quality multimodal demonstration collection in unstructured environments while preserving the natural usability of tool-centric end-effectors. Rather than designing a separate sensing and mounting system for each tool, we use a shared interface that scales across passive and articulated tools with different geometries, contact modes, and actuation mechanisms. Our design follows three goals: (1) \textbf{Portable}: each tool operates as a compact standalone demonstration device. (2) \textbf{Compatible with diverse tools}: the sensing and mounting design remains consistent across tools while preserving natural usability. (3) \textbf{Reproducible and extensible}: the interface is low-cost and easy to extend to new tool-centric end-effectors. We instantiate this interface across passive tools, including spoons, knives, and forks, and articulated tools, including chopsticks and tongs. To facilitate adaptation to new tool geometries, we introduce an LLM-guided design pipeline that
selects and geometrically adapts modular holders
and actuation components through deterministic
CAD fitting and collision verification. Together, this tool family covers spreading, cutting, scooping, grasping, and flipping.

\subsection{Unified Multimodal Sensing System}

We equip each tool-centric end-effector with a category-specific 3D-printed holder: one shared holder design for passive tools and another for articulated tools. Both designs integrate tactile sensing, RGB visual streaming, and 6-DoF pose tracking, while the articulated holder additionally includes an articulation transmission mechanism. This enables tools with different geometries and actuation mechanisms to produce a consistent multimodal data stream for demonstration collection and policy learning, as shown in Fig.~\ref{fig:system}.

\paragraph{Compact and Flexible Tactile Sensing}
We embed compact piezoresistive tactile sensors to capture force-related feedback at the tool-object interface. The sensors follow a three-layer design~\cite{sundaram2019learning}, with a force-sensitive Velostat layer sandwiched between conductive fabric electrodes, as shown in Fig.~\ref{fig:system} (center). Applied pressure changes the resistance of the sensing layer, converting contact force into electrical signals. To handle different tool handles consistently, we use a shared sensing-ring design. Tactile nodes are placed on the inner wall of a 3D-printed enclosure, and each tool handle is wrapped with a silicone sleeve to provide a consistent contact surface. This setup stabilizes installation and transmits forces from the tool tip through the handle to the sensing ring. For passive tools, the ring measures indirect tool-object interaction through the handle; for articulated tools, it captures pressure changes during opening, closing, and object interaction. For passive tools, the sensing ring contains 18 taxels,
each covering a 2~mm $\times$ 2~mm sensing area, while articulated tools use four tactile sensing nodes.

\paragraph{Agentic Tool Adaptation}

\begin{figure*}[t]
    \centering
    \includegraphics[width=0.95\textwidth]{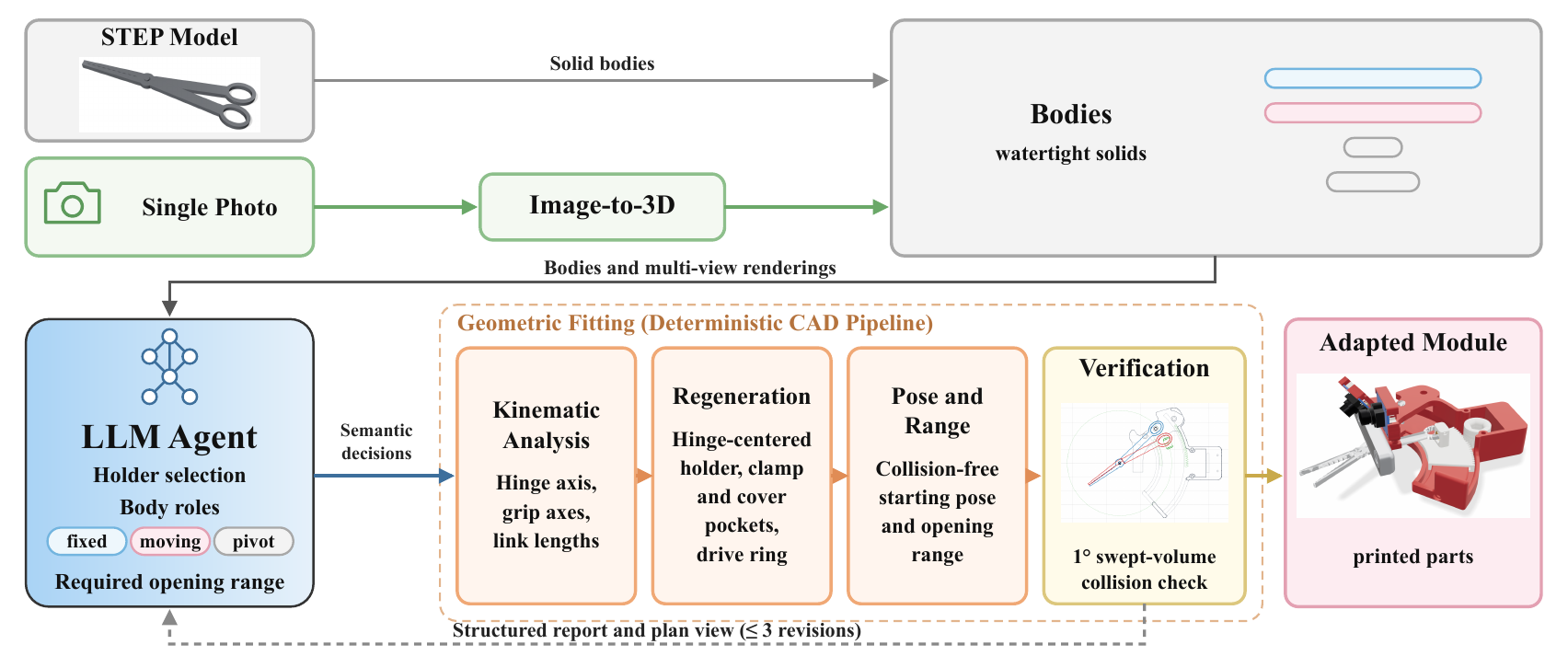}
    \caption{\textbf{Agentic Tool Adaptation Pipeline.}
    Given a STEP model or a single image, an LLM agent identifies tool components and their kinematic roles. A deterministic CAD pipeline then adapts the module geometry, checks for collisions, and provides feedback for iterative refinement.}
    \label{fig:agentic_design}
\end{figure*}
To extend our interface to new tools without manually redesigning each holder, we develop an LLM-guided tool adaptation pipeline, as illustrated in Fig.~\ref{fig:agentic_design}. Given a STEP model or a single image, the pipeline first obtains a geometric representation of the tool. The LLM agent then identifies its kinematic structure, assigns the roles of different components, and selects a compatible holder design. Based on these decisions, a deterministic CAD pipeline adapts the holder and actuation mechanism to the tool's geometry, including hinge alignment, component fitting, and collision checking. The agent can refine its decisions based on geometric validation feedback. By separating semantic reasoning from geometric construction and verification, this approach simplifies the adaptation of our sensorized interface to tools with different shapes and articulation mechanisms. Further details are provided in Appendix~\ref{app:agentic_adaptation}.

\paragraph{Visual Sensing and 6-DoF Pose Tracking}
To capture both scene context and local tool-object interaction, we use a 170-degree fisheye RGB camera for global observations and a close-view monocular camera for the contact region. For 6-DoF tool pose tracking, we support two configurations: a T265 camera that provides pose estimates off-the-shelf, and an OAK-D SR camera that enables offline trajectory reconstruction through SLAM (using the implementation from \cite{umi}). All streams are synchronized at 20~Hz and logged as unified multimodal trajectories.

\begin{figure}[ht]
    \centering
    \begin{minipage}[c]{0.4\linewidth}
        \centering
        \includegraphics[width=\linewidth]{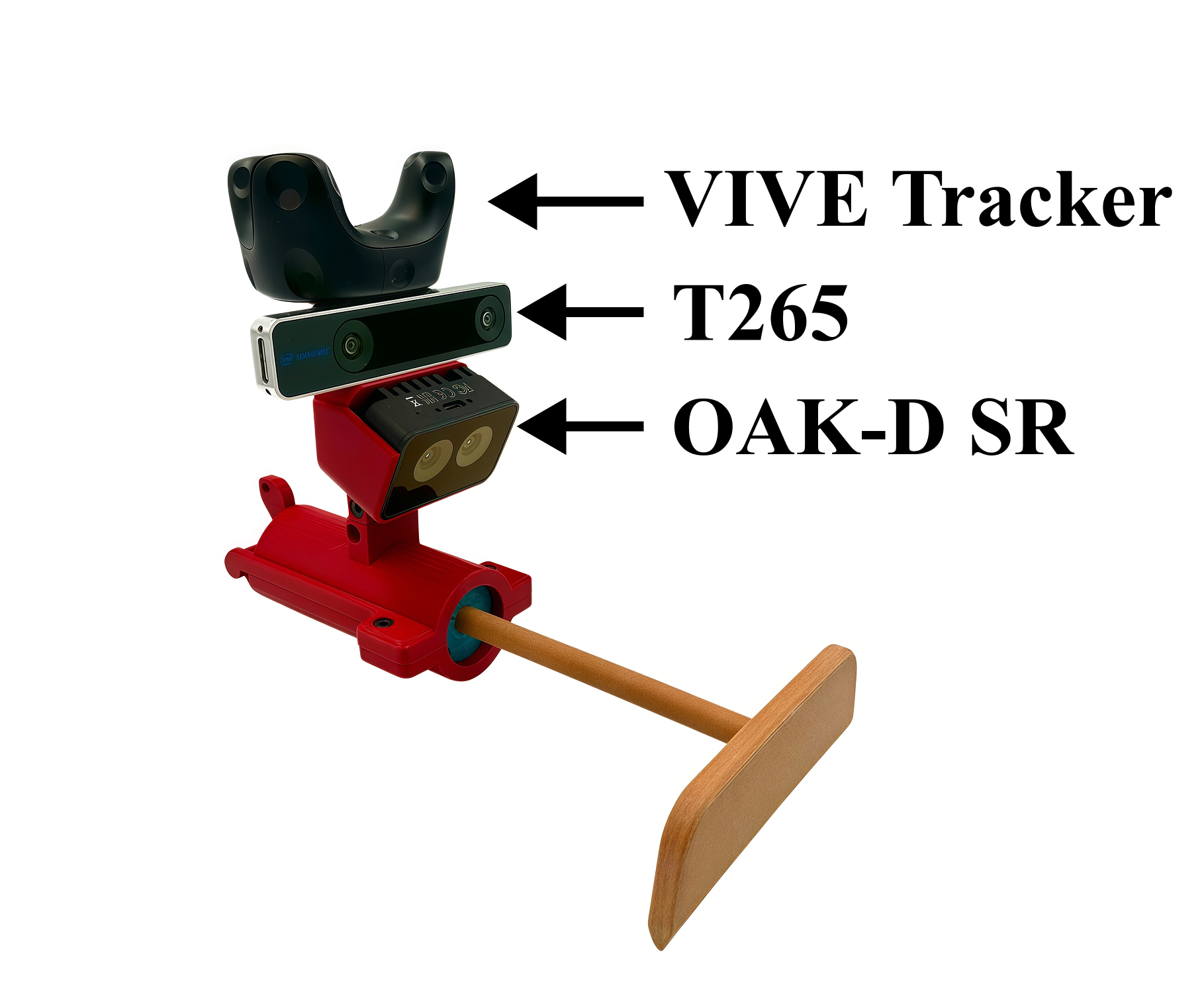}
    \end{minipage}%
    \hfill
    \begin{minipage}[c]{0.6\linewidth}
        \centering
        \footnotesize
        \normalfont
        Tracking Mean Error\\[5pt]
        \setlength{\tabcolsep}{5pt}
        \renewcommand{\arraystretch}{1.2}
        \begin{tabular}{@{}lcc@{}}
            \toprule
            & \makecell{Rotation\\($^\circ$)}
            & \makecell{Position\\(mm)} \\
            \midrule
            T265     & 5.3 & 4.8\\
            OAK SLAM & 5.8 & 7.5 \\
            \bottomrule
        \end{tabular}
    \end{minipage}
    \caption{\textbf{Pose Tracking Accuracy.}
Left: Tracking setup with the VIVE Tracker, T265, and OAK-D SR.
Right: Mean rotational and positional tracking errors of T265 and OAK SLAM across 20 sequences.}
    \label{fig:tracking_accuracy}
\end{figure}

To evaluate tracking accuracy, we attach a VIVE Tracker alongside the cameras and compare the estimated trajectories against VIVE's reference poses.
As shown in Fig.~\ref{fig:tracking_accuracy}, we report the mean absolute trajectory error (ATE) in translation and rotation for both tracking configurations.

\subsection{In-the-Wild Data Collection and Deployment Interface}
Our interface supports both in-the-wild demonstration collection and robot deployment with the same sensorized tool-centric end-effectors. During data collection, each tool operates as a standalone kit with tactile sensing, visual sensing, 6-DoF pose tracking, battery power, and MCUs in a compact portable module. Human operators use the tools directly in natural environments, while synchronized multimodal data are streamed to a mobile device for real-time monitoring. The main components of the kit are listed in Tab.~\ref{tab:specs}. Using this interface, we acquire an in-the-wild multimodal manipulation dataset across diverse indoor and outdoor environments. The dataset preserves the natural usability of everyday tools and contains 20.4 hours of synchronized fisheye RGB, monocular RGB, tactile sensing, and 6-DoF end-effector trajectories across eight tools. As shown in Fig.~\ref{fig:data_stats}, the dataset spans diverse tools, environments, and task instances, providing a broad basis for visuotactile representation learning and downstream policy training.
\begin{wrapfigure}{r}{0.45\linewidth}
\vspace{-0.6em}
    \centering
    \includegraphics[width=\linewidth]{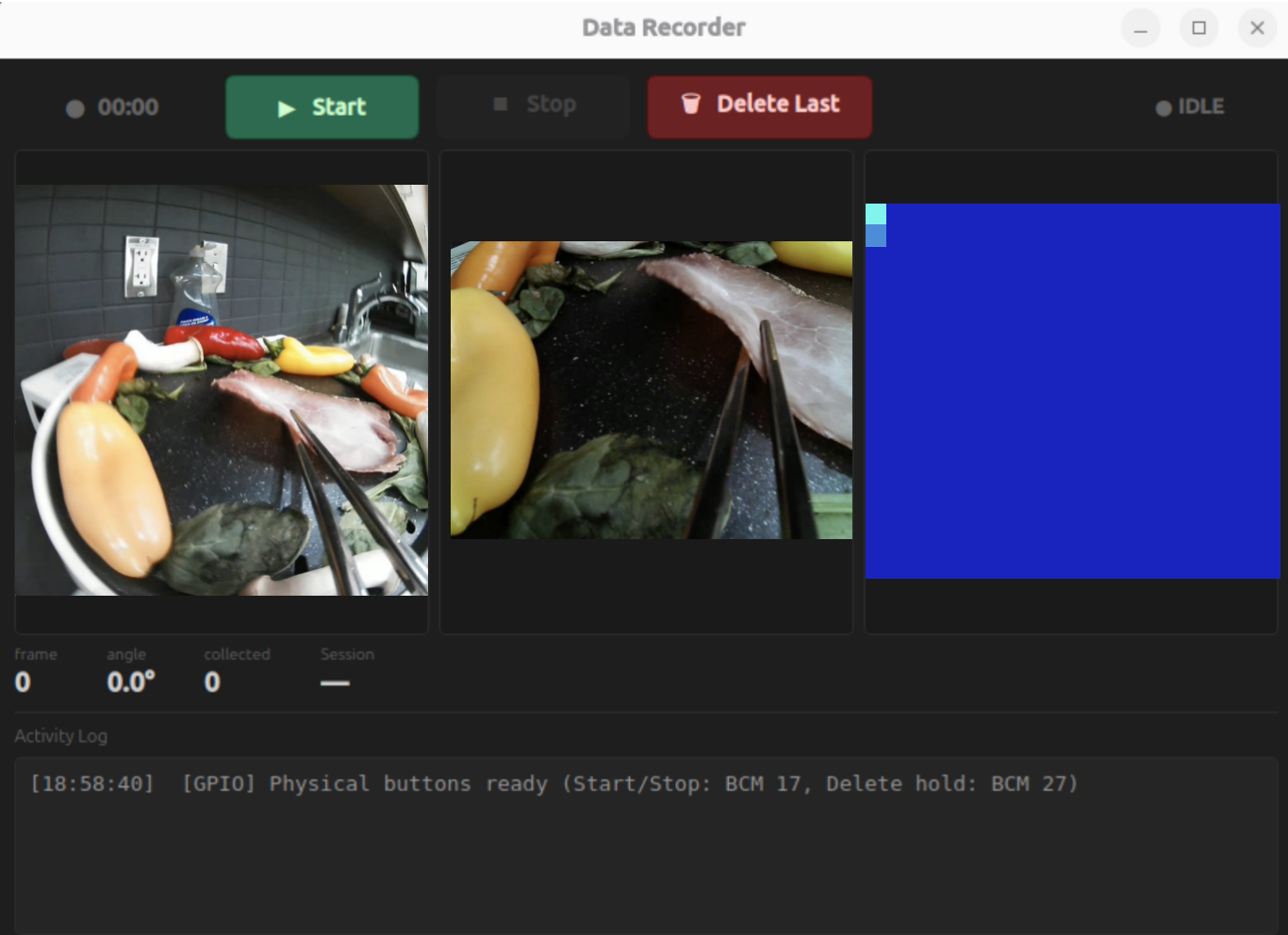}
    \caption{Portable data collection interface for real-time monitoring and sanity checks.}
    \label{fig:interface}
\vspace{-1em}
\end{wrapfigure}
For robot deployment, the same tools are mounted through modular adapters that provide mechanical mounting, tactile I/O routing, and alignment with a shared robot-side hub. For articulated tools such as chopsticks and tongs, the adapter uses pass-through actuation through a bearing-and-gear transmission, with opening and closing driven by an external servo. This keeps the tools lightweight and low-cost while maintaining a consistent sensing and control interface. 
\begin{figure}[ht!]
\vspace{-0.6em}
    \centering
    \includegraphics[width=0.95\columnwidth]{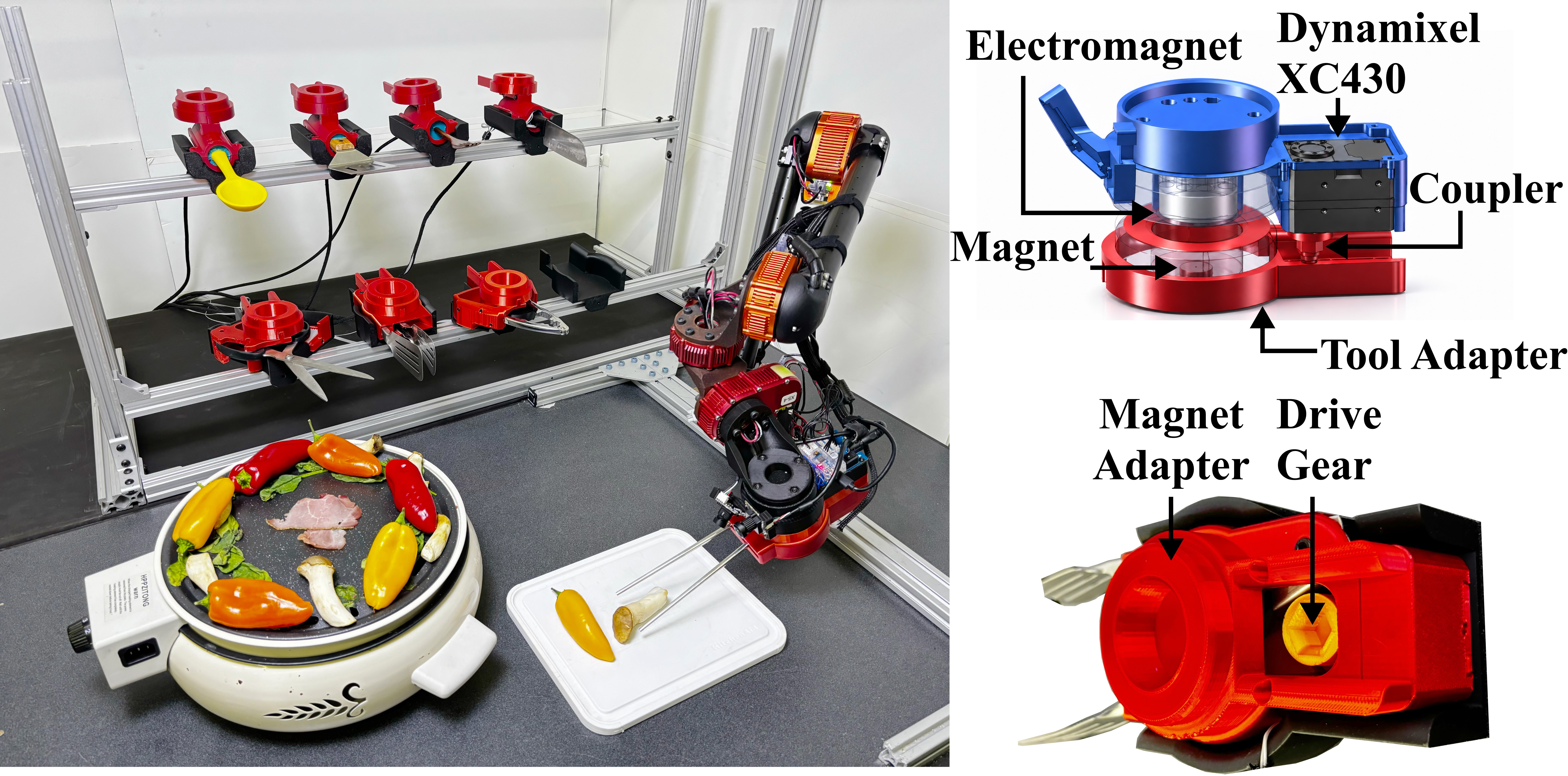}    \caption{Tool dock and autonomous tool-changing system. Tools can be automatically attached to and detached from the robotic arm using a magnetic coupling mechanism controlled by an electromagnet.}
    \label{fig:tool_swapping}
\vspace{-1em}
\end{figure}
To support rapid tool exchange, we use a self-aligning robot-side hub with a hybrid permanent-electromagnetic retention mechanism as shown in Fig.~\ref{fig:tool_swapping}. The electromagnet is energized only during swapping, while the permanent mechanism provides secure attachment during manipulation. During docking, the robot first moves near the target tool, and magnetic attraction guides the final alignment between the hub and adapter. Passive tools, such as knives, forks, and spoons, are directly attached through the adapter, while articulated tools, such as chopsticks and tongs, additionally engage a pass-through actuation mechanism. A hexagonal drive interface then engages with the tool-side socket to transmit actuator torque for articulated tools. In practice, the robot can release one tool and attach another from a docking station in about 10~s, enabling multi-tool execution without manual reconfiguration. 
\begin{table}[t]
\centering
\footnotesize
\caption{Data collection kit specifications and approximate hardware cost.}
\label{tab:specs}
\begin{tabularx}{\columnwidth}{
    @{}
    p{0.29\columnwidth}
    X
    >{\raggedleft\arraybackslash}p{0.15\columnwidth}
    @{}
}
\toprule
\textbf{Component} & \textbf{Model/Part} & \textbf{Cost} \\
\midrule
SLAM camera
    & Intel RealSense T265
    & \$199 \\

Monocular camera
    & ELP USB camera
    & \$45 \\

Fisheye camera
    & ELP USB 170-degree camera
    & \$85 \\

USB hub
    & 3-port USB 3.0 hub
    & \$10 \\

Compute
    & Raspberry Pi 5, 8GB
    & \$200 \\
Tactile readout & 32$\times$32 sensor array board & \$30 \\
Power management
    & PiPower5 HAT
    & \$55 \\

Battery
    & 10,000 mAh PD power bank
    & \$50 \\

Fabrication materials
    & PLA, Velostat, conductive fabric, silicone, and wiring
    & \$5 \\
\midrule
\textbf{Total}
    &
    &
    \textbf{\$679} \\
\bottomrule
\end{tabularx}
\vspace{-1.2em}
\end{table}

\begin{figure*}[!ht]
\vspace{-1.em}
    \centering
    \includegraphics[width=\textwidth]{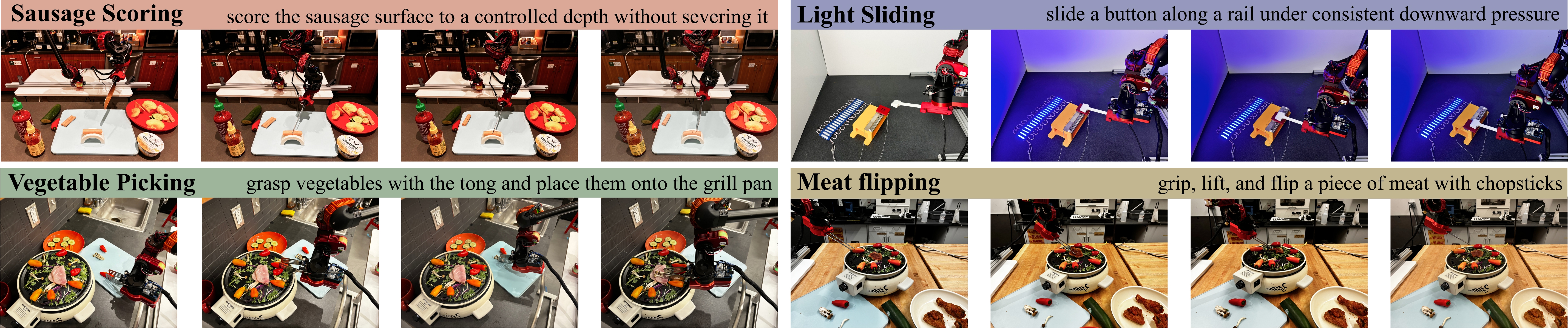}
    \caption{We evaluate TAS on four manipulation skills across three tasks, including evaluations in both lab and in-the-wild settings.}
    \label{fig:task}
    \vspace{-1.3em}
\end{figure*}
\begin{figure*}[!ht]
    \centering
    \includegraphics[width=\textwidth]{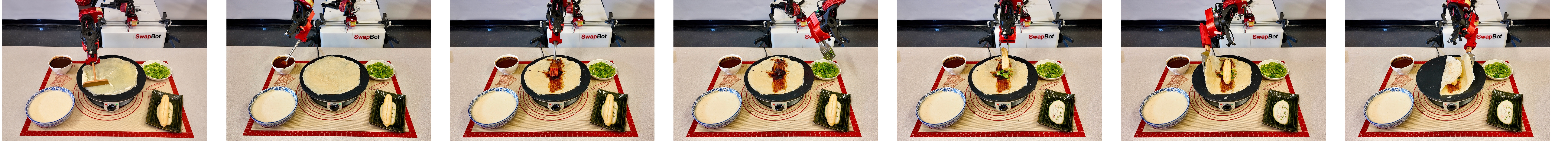}
    \caption{We qualitatively evaluate our system on a multi-stage pancake-making task involving spreading, brushing, grasping, and folding, demonstrating the integration of different tool-use skills.}
    \label{fig:pancake}
    \vspace{-1.3em}
\end{figure*}
\section{Tactile-as-Action}
Complex contact-rich manipulation requires not only precise end-effector motion, but also force-related information that describes how the end-effectors should interact with the object and environment. However, in hand-held demonstration collection regimes, the action label usually comes only from end-effector motion, leaving force intent missing from the action space. To address this, we propose \textbf{Tactile-as-Action (TAS)}, which augments the end-effector pose action with tactile targets. Instead of using tactile signals only as observations, TAS treats future tactile measurements as part of the action target, allowing the policy to represent both the desired motion and the desired contact outcome. Since tactile signals themselves are not directly executable by the robot, we further use a tactile-pose decoder that converts predicted tactile targets into auxiliary position commands for execution.

\subsection{Problem Formulation}

Consider a dataset collected with sensorized tool-centric end-effectors. At time step \(t\), we denote the visual observation as \(\mathcal{O}_t\), the tactile signal as \(\mathcal{T}_t\), and the end-effector state as \(S_t\). We encode the tactile signal into a compact latent representation \(z_t^\tau\), which summarizes the current contact state for policy learning.

A standard imitation learning policy predicts future robot actions over a horizon \(H\) from the current observation:
\[
\hat{S}_{t:t+H}
=
\pi_{\theta}(\mathcal{O}_t, z_t^\tau, S_t),
\]
where the action target is defined only by the future end-effector state trajectory \(S_{t:t+H}\). This formulation can learn smooth motion, but it does not explicitly represent the force intent required for contact-rich manipulation. TAS instead defines the action target as a coupled trajectory of future end-effector states and future tactile latents:
\[
a_t^{\mathrm{TAS}}
=
(\hat{S}_{t:t+H}, \hat{z}^{\tau}_{t:t+H})
=
\pi_{\theta}^{\mathrm{TAS}}(\mathcal{O}_t, z_t^\tau, S_t).
\]
\subsection{Policy Learning with Tactile-as-Action}

We use DINOv3~\cite{simeoni2025cijo} as the visual encoder to extract scene features from \(\mathcal{O}_t\). For tactile representation, we first convert the absolute tactile readings into \(32 \times 32\) tactile heatmaps and encode the heatmap chunk with a TactileVAE. To preserve local contact dynamics, we additionally compute the relative change between raw tactile readings and concatenate the VAE latent of the tactile heatmap to get the final tactile feature. The decoder of the TactileVAE is used only during training with reconstruction and KL regularization:
\[
\mathcal{L}_{\mathrm{rec}}
=
\left\|
\mathrm{Dec}_\psi(z^{\tau,\mathrm{vae}}) - \mathcal{T}^{\mathrm{heatmap}}
\right\|_1,
\]
\[
\mathcal{L}_{\mathrm{KL}}
=
D_{\mathrm{KL}}
\left(
q_\psi(z^{\tau,\mathrm{vae}} \mid \mathcal{T}^{\mathrm{heatmap}})
\| \mathcal{N}(0,I)
\right).
\]
In our implementation, we set \(\lambda_{\mathrm{rec}}=0.1\) and \(\beta_{\mathrm{kl}}=10^{-4}\), which encourages a compact tactile latent space while preserving reconstruction quality. We implement \(\pi_{\theta}^{\mathrm{TAS}}\) using DiT blocks trained with a conditional flow matching objective, similar to~\cite{pi0,bjorck2025gr00t}. Given sampled noise \(x_0\) and a demonstration target \(x_1\), the model learns a time-dependent velocity field \(v_\theta(x_t, t, c)\), where \(x_t\) is an interpolation between \(x_0\) and \(x_1\), \(t \in [0,1]\) is the flow time, and \(c\) denotes the multimodal conditioning input. The condition \(c\) is formed by combining visual features, observed tactile representations, end-effector state features, and per-tool task-conditioning tokens. The conditional flow matching loss is:
\[
\mathcal{L}_{\mathrm{CFM}}
=
\mathbb{E}_{t, x_0, x_1}
\left[
\left\|
v_\theta(x_t, t, c) - (x_1 - x_0)
\right\|^2
\right].
\]

The full training objective is:
\[
\mathcal{L}
=
w_{\mathrm{cfm}}\mathcal{L}_{\mathrm{CFM}}
+
\lambda_{\mathrm{rec}}\mathcal{L}_{\mathrm{rec}}
+
\beta_{\mathrm{kl}}\mathcal{L}_{\mathrm{KL}}.
\]
Here, the CFM term trains the DiT action head, while the reconstruction and KL terms train the TactileVAE branch. In TAS mode, we detach \(z_{\mathrm{target}}\) from the VAE encoder before computing the CFM loss, so flow-matching gradients do not backpropagate through the TactileVAE.

\paragraph{Tactile-Pose Decoder}While TAS jointly predicts future end-effector motion and tactile representations, tactile targets cannot be directly
executed by a robot controller. We therefore introduce a learned tactile-pose decoder \(g_{\phi}\), trained on task-free
robot-attached contact data using the discrepancy between
teleoperation-commanded and observed end-effector poses
as supervision. Conditioned on predicted tactile trajectories
and end-effector motion, the decoder generates auxiliary
pose corrections that are combined with nominal pose targets
to form the final executable commands. In practice, a per-timestep soft gate $\gamma$ controls how much of each correction is applied, reducing the influence of potentially noisy tactile-driven corrections during periods of low tactile activation:

\begin{equation*}
\begin{aligned}
(\Delta\hat{\mathbf S},\gamma)
&= g_\phi(
\hat{\mathbf z}^{\tau}_{t:t+H},
\hat{\mathbf S}_{t:t+H}),\\
\mathbf S^{\mathrm{cmd}}_{t:t+H}
&= \hat{\mathbf S}_{t:t+H}
+ \gamma_{t:t+H}\odot\Delta\hat{\mathbf S}_{t:t+H}.
\end{aligned}
\end{equation*}

\subsection{Training and Inference}
Following~\cite{umi}, we adopt a relative action representation to facilitate transferring in-the-wild demonstrations to robot execution. Training proceeds in three stages. First, we train TAS on a large-scale in-the-wild dataset collected across diverse scenes, tools, users, and task instances. This stage learns visual features, tactile representations, and task/tool conditioning embeddings. We also train a task-and-tool predictor from current visual observations to provide high-level conditioning for end-effector selection and long-horizon execution. Second, we fine-tune the DiT action head and task predictor on downstream manipulation tasks, adapting the pretrained representations to task-specific contact-rich behaviors.

Third, we train the tactile-pose decoder using a robot-attached contact dataset for each tool. The sensorized tool is mounted on the robot and teleoperated to make contact with the environment, providing paired end-effector commands and tactile changes. We train a separate flow-matching model~\cite{chisari2024learning} to map the tactile representation described above, which contains both tactile latent chunks and tactile-change chunks, to auxiliary pose corrections. The supervision target is defined as the residual between the current end-effector pose and the desired pose specified by the teleoperation command. Each tool uses a separate linear projection, allowing tool-specific tactile responses to occupy separate feature spaces. The embedded features are passed through a three-layer MLP with widths \(256\)-\(256\)-\(128\), producing a conditioning vector \(\mathbf{c} \in \mathbb{R}^{128}\). The velocity field network is a three-layer MLP with widths \(256\)-\(256\)-\(256\). It takes the noisy action chunk \(\mathbf{x}_t\), a sinusoidal flow-time embedding, and \(\mathbf{c}\), and predicts \(\hat{\mathbf{v}}_\theta(\mathbf{x}_t,t,\mathbf{c})\).

At inference time, TAS predicts a future end-effector action chunk and tactile representation chunk from the current visual input, tactile signal, and end-effector state. The tactile-pose decoder converts the predicted tactile chunk into auxiliary position commands, which are fused with the directly predicted end-effector commands and executed by a compliance controller. This enables contact-sensitive behavior while remaining compatible with position-based robot control.
\section{Experiments}
Our experiments aim to answer the following questions. 
\textbf{(1) Tactile sensing characterization:} 
How sensitive and consistent are our compact, tool-specific tactile sensors across different tools within the same category? 
\textbf{(2) Policy learning with TAS:} 
Can tool-centric in-the-wild demonstrations be transferred into effective robot policies? Does treating tactile signals as part of the action target improve performance on complex, contact-rich manipulation tasks?

\subsection{Characterizing Tool-Specific Tactile Sensing}
\begin{figure}[ht!]
    \centering
    \includegraphics[width=\columnwidth]{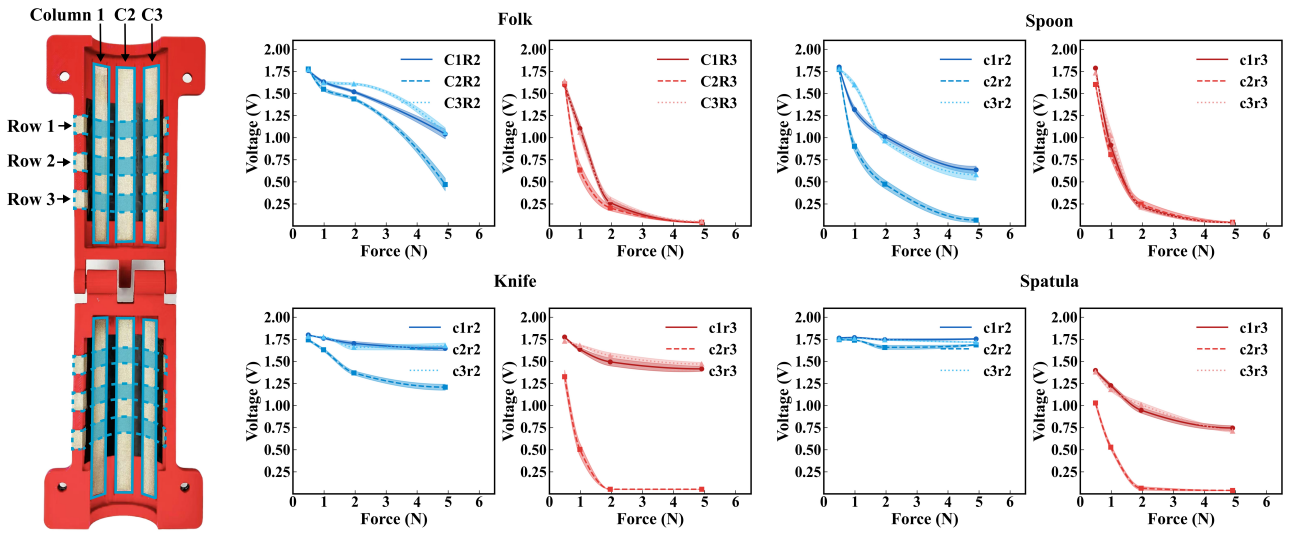}
    \caption {Force response of tactile sensors by applying known weights at fixed contact points.}
    \label{fig:char}
\end{figure}
Sensing consistency and sensitivity are important for policy learning, since saturated or inconsistent tactile signals can degrade policy performance. We characterize our tactile sensors across different tools and the same tool with multiple instances. For passive tools, we apply known weights at fixed contact points and record the tactile response. As shown in Fig.~\ref{fig:char}, we plot response curves from representative sensing locations, using the mean to show force response and the standard deviation to show sensitivity variation across instances. For articulated tools, we rotate the articulated component to press a strain gauge and compare tactile readings with force measurements from the strain gauge. Across both passive and articulated tools, the sensors respond consistently to force changes, suggesting that our sensing design provides reproducible force-related feedback across tools within the same category.

\begin{table*}[!t]
\centering
\small
\begin{tabularx}{\textwidth}{l *{10}{>{\centering\arraybackslash}X}}
\toprule
\textbf{Method} &
\multicolumn{2}{c}{\textbf{Sausage Scoring}} &
\multicolumn{2}{c}{\textbf{Vegetable Picking}} &
\multicolumn{2}{c}{\textbf{Meat Flipping}} &
\multicolumn{3}{c}{\textbf{Overall}} \\
\cmidrule(lr){2-3}\cmidrule(lr){4-5}\cmidrule(lr){6-7}\cmidrule(lr){8-10}
& \textbf{Lab} & \textbf{In-the-Wild}
& \textbf{Lab} & \textbf{In-the-Wild}
& \textbf{Lab} & \textbf{In-the-Wild}
& \textbf{Lab} & \textbf{In-the-Wild}
& \textbf{All} \\
\midrule
VBC
  & 4/20 & 3/20
  & 7/20 & 5/20
  & 3/20 & 2/20
  & 23.3\% & 16.7\% & 20.0\% \\
VTBC
  & 7/20 & 5/20
  & 9/20 & 9/20
  & 6/20 & 4/20
  & 36.7\% & 30.0\% & 33.3\% \\
TAS w/o decoder
  & 9/20 & 4/20
  & 7/20 & 10/20
  & 8/20 & 7/20
  & 40.0\% & 35.0\% & 37.5\% \\
TAS w/o pretrain
  & 16/20 & 9/20
  & 18/20 & 11/20
  & 13/20 & 10/20
  & 78.3\% & 50.0\% & 64.2\% \\
TAS Full
  & \textbf{18/20} & \textbf{16/20}
  & \textbf{19/20} & \textbf{18/20}
  & \textbf{15/20} & \textbf{14/20}
  & 86.7\% & 80.0\% & \textbf{83.3\%} \\

\bottomrule
\end{tabularx}
\caption{\textbf{Success rates on contact-rich tool manipulation tasks.}
We evaluate sausage scoring, vegetable picking with tongs, and meat flipping with chopsticks in both lab and in-the-wild scenes. Each cell reports success over 20 evaluation rollouts, and the overall column aggregates all six settings. Ablations assess the contributions of auxiliary tactile
prediction, tactile-driven action correction, and
in-the-wild pretraining. TAS jointly predicts future tactile targets together with robot actions, and the tactile-pose decoder translates these predicted tactile targets into executable pose, substantially improving success rate of contact-rich manipulation. In-the-wild pretraining further improves robustness under diverse deployment conditions.}
\label{tab:main_results}
\vspace{-1em}
\end{table*}
\subsection{Tasks and Evaluation Results}


\textbf{Tasks.} We evaluate TAS on four manipulation skills organized into three contact-rich manipulation tasks, as shown in Fig.~\ref{fig:task}. 
(1) \textbf{Light sliding} requires the robot to press a light module while sliding it along a rail; insufficient pressure causes the light to turn off. 
(2) \textbf{Sausage scoring} requires using a knife to make one controlled cut about halfway through the sausage before frying, without fully separating it.
(3) \textbf{Grill preparation} requires a long-horizon sequence in which the robot uses tongs for \textbf{vegetable picking} and chopsticks for \textbf{meat flipping}. We evaluate vegetable picking and meat flipping
as two stages of grill preparation and report their
success rates separately. We additionally demonstrate their sequential integration with autonomous tool switching as a qualitative system-level example. The task-and-tool predictor provides the corresponding tool-conditioning token, allowing the policy to transition from the tong-based stage to the chopstick-based stage. Together, these tasks test sustained force regulation, controlled cutting, grasping, tool switching, and articulated tool use.

\textbf{Baselines.}
We compare TAS against two baselines. 
\textbf{VBC} is a flow-matching policy \cite{chisari2024learning} trained with visual observations only. 
\textbf{VTBC} uses the same architecture but taking both visual and tactile signals as observations to predicts end-effector motion. 
\textbf{TAS} uses the same visual and tactile observations as VTBC, but additionally predicts future tactile targets as part of the action representation. We further evaluate two ablations: TAS w/o decoder jointly predicts future tactile targets and robot actions but does not utilize the predicted tactile trajectory into positional command; TAS w/o pretrain uses the full
TAS architecture but is trained only on downstream task demonstrations without in-the-wild data pretraining. VBC, VTBC, TAS w/o decoder, and full TAS are pretrained on the same 20.4-hour in-the-wild dataset, while TAS w/o pretrain is trained only on the downstream task demonstrations. \textbf{Results.}
We collect 150 demonstrations for each downstream task using our sensorized tool-centric end-effectors in lab environment and train all methods with the same data. For each method and task, we run 20 evaluation rollouts with randomized initial object poses.

\begin{figure}[ht!]
\vspace{-0.6em}
    \centering
    \pdfimageresolution=300\relax
    \includegraphics[width=0.95\columnwidth]{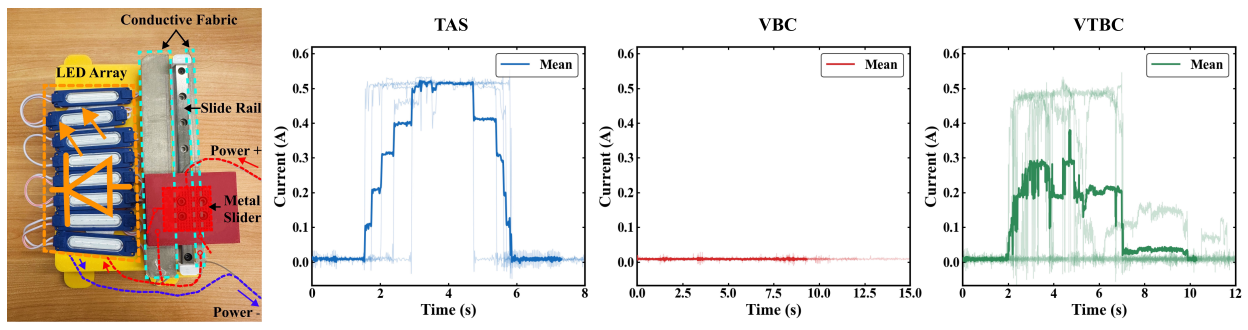}    \caption{\textbf{Light sliding task and contact response.}
    The slider must be pressed downward while moving along the rail to close the circuit and turn on the light; insufficient pressure causes the light to turn off. We record the current curves during task execution for three policy classes. }
    \label{fig:light_ana}
\end{figure}
As shown in Tab.~\ref{tab:light_sliding}, TAS achieves 19/20 success on light sliding, compared with 4/20 for VBC and 7/20 for VTBC. This task requires sustained downward pressure throughout the sliding motion: the light turns off if the robot fails to maintain sufficient contact with the button. VBC often learns the nominal sliding motion but fails to maintain contact, sometimes moving above the rail or relying only on incidental friction. VTBC observes tactile signals, but because tactile is not incorporated into the action target, it often produces excess or discontinuous pressing by exploiting the passive compliance. This excessive force can create friction large enough to impede forward sliding motion; once the accumulated stress exceeds a threshold, the end-effector abruptly slips off the button entirely and lands directly on the rail, causing task failure. In contrast, TAS predicts future tactile targets and converts them into auxiliary position commands, enabling more stable pressing throughout the sliding motion. As shown in Fig. ~\ref{fig:light_ana}, TAS maintains smooth and continuous current during sliding, VTBC produces discontinuous pressing with fluctuating current, and VBC often barely contacts the slider, resulting in near-zero current despite visually plausible motion.

In \textbf{sausage scoring}, the nominal policy predicts
task-dependent cutting motions, while the tactile-pose decoder provides contact-related Cartesian corrections. Their combination allows TAS to better coordinate blade motion and contact during cutting. VBC often fails to maintain downward contact, either scratching only the surface or continuing the cutting motion in the air. VTBC incorporates tactile observations but often applies excessive pressure, cutting completely through the sausage. TAS avoids both failure modes by predicting tactile targets that help regulate contact force throughout the cut, resulting in more balanced pressure and smoother blade motion. 

In \textbf{vegetable picking} and \textbf{meat flipping}, TAS improves articulated-tool manipulation. VBC often drops objects or closes the tool in the air due to the lack of tactile feedback. VTBC observes tactile signals, but does not explicitly link them to action targets; when tactile readings deviate from the expected pattern, the policy often stalls instead of advancing to the next phase. For example, during meat flipping, VTBC may keep gripping without transitioning to the rapid lift-and-flip motion, even after the chopsticks have made sufficient contact. TAS addresses this by predicting future tactile targets, providing contact-related information during grasping and manipulation.

We further conduct an ablation study on the effects of future tactile prediction, the tactile-pose decoder, and in-the-wild pretraining. As shown in Tab.~\ref{tab:main_results}, full TAS achieves the highest overall success rate. The largest performance improvement arises when predicted
tactile targets are translated into executable corrections. TAS w/o decoder (37.5$\%$) still predicts future tactile targets but uses them only as an auxiliary objective, as in \cite{heng2025vitacformer}, and barely improves over VTBC, while in-the-wild pretraining primarily improves performance under diverse unstructured scenarios. Overall, TAS improves contact stability, force regulation, and articulated tool use across both controlled lab settings and more varied in-the-wild scenes.

\textbf{Qualitative Evaluation.} Beyond the quantitative TAS benchmarks, we demonstrate pancake making as a multi-stage tool-centric manipulation task involving spreading, brushing, grasping, and folding. Unlike individual skill evaluations, this task requires the robot to perform different tool interactions sequentially. As shown in Fig.~\ref{fig:pancake}, the robot carries out these steps to complete the pancake-making process. This demonstration highlights the ability of our system to handle diverse contact-rich interactions within a single multi-step task.

\begin{table}[t]
\centering
\small
\setlength{\tabcolsep}{4pt}
\begin{tabular}{lclclc}
\toprule
\textbf{VBC} & 4/20 (20\%) &
\textbf{VTBC} & 7/20 (35\%) &
\textbf{TAS} & \textbf{19/20 (95\%)} \\
\bottomrule
\end{tabular}
\caption{\textbf{Light sliding.} Success rate over 20 rollouts.}
\label{tab:light_sliding}
\vspace{-1em}
\end{table}

\section{Discussion}

We present a unified sensorized interface for tool-centric end-effectors that enables large-scale in-the-wild multimodal demonstration collection while preserving the natural usability of everyday tools. Using data collected with this interface, we train TAS, which treats tactile feedback as part of the action target rather than merely as an observation. Our experiments show that TAS improves contact-rich manipulation by better regulating force-sensitive behaviors, including sustained pressing, controlled cutting, and articulated tool use. We also demonstrate a modular deployment interface that allows the same sensorized tools to be used for both human demonstration collection and robot execution.
However, several limitations remain. Our tactile sensor placement is currently guided by human intuition rather than optimized for policy learning. In addition, although our agentic modular design supports different tools, they still require category-specific designs and calibration, which may limit scalability to more irregular tool geometries. Although additive fusion with a learned soft gate improves contact-rich manipulation in our experiments, nominal motion and tactile-driven corrections may occasionally overlap or conflict in contact-sensitive directions. 
Future work will investigate adaptive contact-aware fusion to better coordinate task progress and contact regulation, alongside data-driven sensor placement and more flexible tool adaptation.




\section*{ACKNOWLEDGMENT}
This work was (partially) funded by grants from the Office of Naval Research (\#N00014-24-S-B001 and STTR 25.A) and Amazon. We gratefully acknowledge gifts from Collaborative Robotics, Cruise, Grab, and others. We thank members of the Washington Embodied Intelligence and Robotics Development Lab, Wearable Intelligence Lab, and the Personal Robotics Lab for their thoughtful comments and feedback on versions of this draft.

\section{Appendix}
\subsection{In-the-wild Dataset}
\paragraph{Data collection}

We collect an in-the-wild multimodal manipulation dataset using the proposed sensorized tool-centric end-effectors across diverse indoor and outdoor environments. The dataset preserves the natural usability of everyday tools and contains 20.4 hours of synchronized fisheye RGB, monocular RGB, tactile sensing, and 6-DoF end-effector trajectories across 8 tool categories. As shown in Figure~\ref{fig:data_stats}, it spans diverse tools, environments, and task instances, supporting visuotactile representation learning and downstream policy training.
During data collection, RGB, tactile, articulation, and pose streams are stored locally and streamed wirelessly to a lightweight mobile interface. The interface provides real-time visualization and sanity checks of sensor status, recording progress, RGB streams, and tactile activity, allowing users to check data quality during collection. At the same time, users can start and stop recording with one button, delete the previous trajectory with another, and monitor the recording state through an LED indicator without constantly checking the UI. This keeps the collection procedure lightweight while allowing users to operate the tools naturally.
\paragraph{Data Curation}
To ensure training quality, we apply an automated filtering pipeline to remove corrupted or low-quality demonstrations. We discard episodes with missing sensor streams, severe pose-tracking jerkiness, or obvious synchronization errors across modalities. In addition, each trajectory is scored using motion smoothness, tracking jerkiness, idle time, and tactile activity.

\begin{figure*}[!ht]
    \centering
    \includegraphics[width=\textwidth]{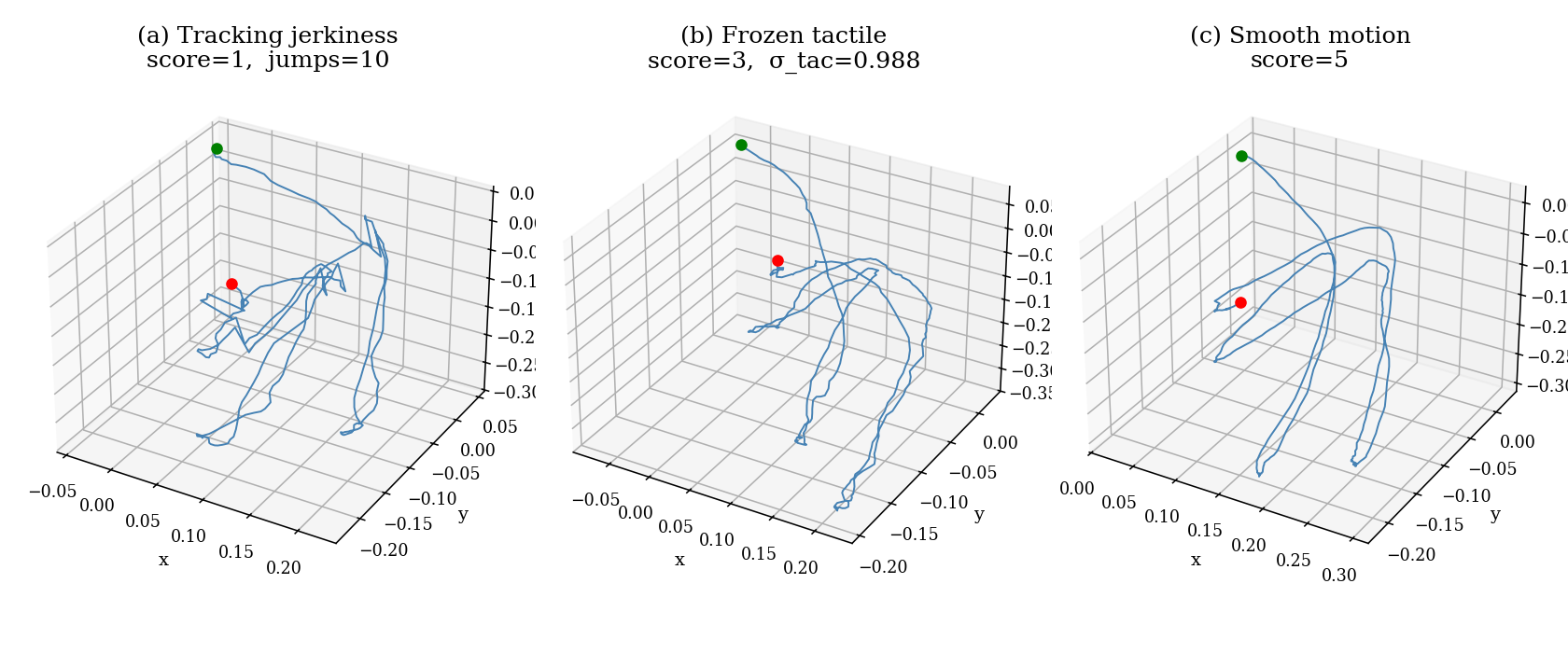}
    \caption {Representative examples of trajectory quality filtering. (a) Tracking jerkiness caused by pose discontinuities. (b) Frozen tactile signal, indicating the synchronized contact was not recorded correctly. (c) A retained episode with smooth, continuous motion and meaningful tactile activity.}
    \label{fig:failure}
\end{figure*}

We measure trajectory motion smoothness using normalized mean absolute jerk:
\[
J = \frac{1}{L} \cdot \frac{1}{T-2} \sum_t
\left|
\frac{\Delta^3 p_t}{\Delta t^3}
\right|,
\]
where \(p_t\) is the end-effector position, \(L=\sum_t |p_{t+1}-p_t|\) is the total path length, and \(\Delta^3 p_t\) is the third finite difference of position. The smoothness score is then
\[
S = \frac{1}{1+J}.
\]

We also penalize tracking jerkiness and idle segments. Tracking jumps are detected when the single-step displacement exceeds \(\theta_{\mathrm{jump}}=2.5\,\mathrm{cm}\), and idle frames are detected when the end-effector velocity falls below \(\theta_{\mathrm{still}}=2\,\mathrm{mm/s}\). These terms define jump and idle penalty factors \(P_{\mathrm{jump}}\) and \(P_{\mathrm{idle}}\). The final composite score is:
\[
\mathrm{score}
=
100 \times S \times P_{\mathrm{jump}} \times P_{\mathrm{idle}}.
\]

Finally, we check tactile activity to remove episodes where the tactile signals are still. We compute the average temporal standard deviation across tactile elements:
\[
\sigma_{\mathrm{tac}}
=
\frac{1}{d}
\sum_{k=1}^{d}
\operatorname{std}_t(x_{t,k}),
\]
where \(x_{t,k}\) is the \(k\)-th tactile element at time \(t\). Episodes with insufficient tactile activity, $\sigma_{\mathrm{tac}} < \tau_{\mathrm{tac}}$,
are rejected. Among the remaining episodes, we rank trajectories using the composite motion-quality score and retain the highest-quality demonstrations.

\subsection{Implementation Details of Agentic Tool Adaptation}
\label{app:agentic_adaptation}

\paragraph{Tool Representation}
Our pipeline accepts either a STEP model or a single image of a tool. STEP models provide solid bodies that can be used directly for geometric fitting. For image inputs, we support two approaches to tool representation.

In \textit{detailed mode}, an image-to-3D model reconstructs the tool as a mesh with semantically separated parts, such as handles, blades, and pivots. Since these parts do not necessarily correspond to the tool's moving bodies, the agent groups them based on their kinematic roles. When overlapping regions near a joint are fused into a single mesh, the agent identifies a splitting plane to separate them. Each group is then converted into a watertight solid through voxelization and re-meshing. The agent also estimates the overall scale based on the input image and typical tool dimensions.

In \textit{quick mode}, we skip 3D reconstruction and instead use a parametric representation. The agent identifies the tool's kinematic family and estimates parameters describing its handles, arms, pivot, and working end. These parameters are used to construct a simplified tool model, enabling faster adaptation at the cost of geometric fidelity.

\paragraph{Semantic Reasoning}
Given the tool representation, the LLM agent selects a compatible mounting mechanism from our existing designs: a static shell for passive tools, or a scissor-style holder or chopstick-style fastener for articulated tools. It also assigns functional roles to each body, such as fixed side, moving side, pivot, or unused component, and determines the required opening range. For passive tools, the agent additionally determines the handle orientation and placement within the holder.

\paragraph{Geometry-Aware Module Fitting}
Based on the agent's decisions, a deterministic CAD pipeline adapts the selected module to the tool geometry. For passive tools, the pipeline adjusts the static shell to fit the tool's size, shape, and placement. For articulated tools, it identifies the hinge axis and adapts the holder and transmission components to match the tool's geometry and opening motion. The pipeline then checks for collisions throughout the motion and adjusts the geometry where needed to ensure a collision-free opening range.

\paragraph{Validation and Revision}
After fitting, the CAD pipeline returns a structured validation report and a plan view to the agent. Based on this feedback, the agent can revise its semantic decisions, such as body assignments, grouping, or scale, and repeat the fitting process. The resulting design is then submitted to a web viewer for independent geometric validation.

This separation keeps geometric construction and collision checking within deterministic procedures, while allowing the LLM to focus on interpreting tool structure and selecting suitable configurations.

\subsection{Tool Swapping Mechanism}
To deploy the same sensorized tools on a robot, we design a modular tool-swapping mechanism that supports attachment, actuation, and exchange without manual reconfiguration. Each tool is mounted through a category-specific 3D-printed holder. Passive tools use a shared holder that fixes the tool handle and routes tactile wiring. Articulated tools use a holder that fixes one component while allowing the other component to rotate. For robot deployment, each tool-side holder connects to a modular adapter that provides mechanical coupling, RGB streaming, tactile I/O routing, and alignment with the robot-side hub. The robot-side hub uses a hybrid permanent-electromagnetic coupling to secure the tool during manipulation and release it during tool exchange.

During docking, the robot first moves near the target tool, and magnetic attraction guides the final alignment between the hub and adapter. Passive tools, such as knives, forks, and spoons, are directly attached through the adapter, while articulated tools, such as chopsticks and tongs, additionally engage a pass-through actuation mechanism. A hexagonal drive interface then engages with the tool-side socket to transmit actuator torque for articulated tools.

A naive electromagnetic coupling requires continuous energization to maintain attachment, which increases power consumption, causes heat buildup, and can even deform 3D-printed components. Instead, we use a hybrid permanent-electromagnetic retention mechanism. During manipulation, a permanent magnet provides passive holding force without consuming power. During tool release, the electromagnet is briefly energized with opposite polarity to generate a repulsive force and eject the tool. The electromagnet is then immediately turned off. By limiting electromagnet activation to the release phase, the mechanism avoids thermal accumulation while maintaining reliable tool retention during manipulation. In practice, a complete tool swap takes approximately 10 seconds, including robot motion to and from the docking station. This lets one robot switch among sensorized tools without manual reconfiguration.

\subsection{Tactile Sensing Implementation}
The tactile sensors are fabricated from copper-nickel conductive fabric and Velostat. To accommodate the limited surface area of tools, we implement the sensors in a matrix layout, where sensing nodes are formed at the intersections of orthogonal electrode rows and columns. This configuration enables an n $\times$ n sensor array using only 2n electrodes, reducing wiring complexity while keeping the design low-cost and easy to customize through laser cutting. This fabrication process is shared across all tools, with tool-specific changes only in the ring geometry. We show the design and placement of tactile sensors for each tool in Fig.~\ref{fig:system}.

\paragraph{Passive Tools}
We select four passive tools as representative examples, including a fork, spoon, spatula, and knife. Since tool handles vary in shape and size, we first mold each handle with a cylindrical silicone insert with a consistent outer diameter of 37 mm and height of 88 mm. This standardizes diverse handle geometries and enables assembly with a shared sensing sleeve.

We fabricate the sensing sleeve using 3D-printed PLA. This sensing sleeve serves as a rigid outer housing for the silicone-covered tool handle. The sleeve consists of two semi-cylindrical shells that are positioned above and below the tool handle, forming a rigid housing with embedded tactile sensors. A hinge on one side allows the sleeve to open and close, making tool insertion, fixation, and replacement straightforward.

To collect force feedback, we attach ring-shaped piezoresistive tactile sensor arrays to the inner walls of the two shells. Each shell uses a matrix layout of conductive fabric electrodes and Velostat, forming sensing nodes at their intersections. The two shells share the same layout and provide 18 sensing nodes around the tool handle. During tool-object interaction, forces applied at the tool are transmitted through the tool body and silicone insert to the sensing sleeve, allowing the sensor matrix to capture pressure distribution during passive tool use. To characterize the tactile response, we apply known weights at fixed contact points and record the corresponding sensor readings. Additional response curves across tool instances are provided below.
\begin{figure*}[ht!]
    \centering
    \includegraphics[width=\linewidth]{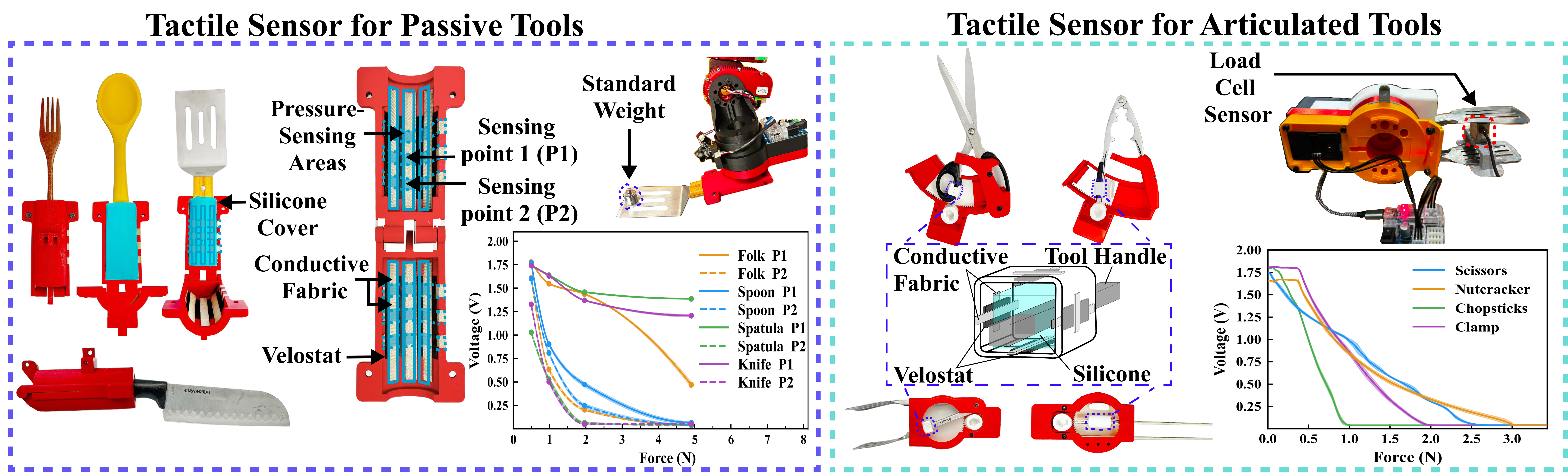}
    \caption {Tactile sensing implementation and force response measurement.}
    \label{fig:passive}
\end{figure*}

\paragraph{Articulated Tools}
We select four articulated tools, including tongs, chopsticks, scissors, and a nutcracker. Unlike passive tools with fixed structures, these tools rely on the rotational motion of one side relative to the other to achieve opening and closing during use. We therefore design holders that fix one component of each tool while allowing the other component to rotate. For example, one chopstick is fixed while the other rotates about a designated axis; tongs, scissors, and the nutcracker follow the same fixed-moving structure. Each articulated tool is mounted with one end fixed in the holder, while the movable end is inserted into a tactile sensing ring connected to a geared sliding mechanism. The sliding component moves along a curved rail whose trajectory matches the tool’s rotational path. As the slider moves, it drives the movable component to rotate, enabling tool opening and closing.

To reduce the influence of differences in tool-handle shape and size on pressure sensing, we wrap the portion of the tool handle inserted into the sensing ring with silicone. Tactile sensing nodes are placed on the top, bottom, left, and right inner surfaces of the sensing ring, with each node formed by conductive fabric electrodes and a Velostat layer. This layout allows the ring to detect pressure from multiple directions during opening, closing, and object interaction. During manipulation, contact forces are transmitted through the tool body and handle to the sensing ring, allowing the sensors to capture force feedback for articulated tool use.




\subsection{TAS Details}
\label{app:tas}
\subsubsection{Tactile Representation}
\label{tact_rep}

As for the tactile signal, raw tactile readings are first converted into \(32 \times 32\) tactile heatmaps. The heatmap layout is shared across all tools, where each region corresponds to a specific tactile sensor position. For tool-specific regions that are not used, such as passive-tool regions in articulated tools or articulated-tool regions in passive tools, the corresponding heatmap values are set to zero. The absolute tactile heatmap is then encoded by a TactileVAE into a compact latent representation. To preserve short-term contact dynamics, we concatenate this VAE latent with the relative change between consecutive raw tactile readings. The resulting tactile representation captures both the absolute contact pattern and local pressure changes, which are important for force-sensitive manipulation.

\subsubsection{TactileVAE Training}
The TactileVAE is trained with an L1 reconstruction loss and a KL regularization term:
\begin{equation*}
\begin{aligned}
\mathcal{L}_{\mathrm{VAE}}
={}& \lambda_{\mathrm{rec}}
\left\|
\mathrm{Dec}_{\psi}(z^{\tau,\mathrm{vae}})
- \mathcal{T}^{\mathrm{heatmap}}
\right\|_1 \\
&+ \beta_{\mathrm{kl}}
D_{\mathrm{KL}}\left(
q_{\psi}(z^{\tau,\mathrm{vae}}
\mid \mathcal{T}^{\mathrm{heatmap}})
\,\|\, \mathcal{N}(0,I)
\right)
\end{aligned}
\end{equation*}
We use \(\lambda_{\mathrm{rec}}=0.1\) and \(\beta_{\mathrm{kl}}=10^{-4}\). The decoder is used only for training-time reconstruction supervision and visualization; it is not used during robot deployment.

\subsubsection{Model Architecture}

Our policy is built on a Diffusion Transformer (DiT) that generates action chunks using a Conditional Flow Matching (CFM) objective. The observation encoder consists of three modality branches.

\textbf{Vision.} We use a pretrained DINOv3 encoder to process two camera views, including monocular and fisheye RGB images, resized to \(224 \times 224\). Each camera view has its own patch projection layer initialized from pretrained weights, while the transformer body is shared. A learned view embedding is added to the patch tokens to distinguish camera viewpoints.

\textbf{Proprioception.} The end-effector relative pose and tool articulation state are projected into the model hidden dimension using a two-layer MLP for each observation frame.

\textbf{Tactile.} A tool-conditioned convolutional VAE encodes each \(32 \times 32\) tactile heatmap into a 32-dimensional latent. The VAE encoder and decoder are conditioned on a tool embedding. To preserve contact dynamics, we concatenate the VAE latent with the relative change between consecutive raw tactile readings, and then project the combined tactile representation to the model hidden dimension using a two-layer MLP.

A sinusoidal frame-index embedding is added to all observation tokens to encode temporal position within the observation window. The full observation context contains the task token, vision tokens, proprioceptive tokens, and tactile tokens. The DiT action head acts as a denoiser in the conditional flow matching process: at each flow time, it takes a noisy action chunk together with the multimodal observation context and predicts the velocity field used to denoise the trajectory toward the demonstration target. The DiT uses cross-attention blocks to condition this denoising process on the multimodal context. Each DiT block is additionally modulated through adaptive layer normalization using the CFM timestep embedding and a learned task/tool embedding, allowing the same model to adapt its denoising dynamics across tools and tasks.

In TAS mode, the denoising target is a future chunk containing both end-effector actions and tactile latents:
\[
x_1 =
\left[
S_{t:t+H},
z^\tau_{t:t+H}
\right].
\]
This allows the policy to predict future motion together with future tactile intent.

\subsubsection{Policy Training}
\begin{table}[t]
\centering
\small
\setlength{\tabcolsep}{6pt}
\begin{tabular}{lc}
\toprule
\textbf{Hyperparameter} & \textbf{Value} \\
\midrule
DiT layers & 12 \\
Attention heads & 12 \\
Hidden size & 768 \\
Prediction horizon & 32 \\
Tactile VAE latent dim & 32 \\
Tactile change dim & 22 \\
Action dim & 8 \\
TAS target dim & 62 \\
Optimizer & AdamW \\
Weight decay & \(1\times10^{-4}\) \\
Gradient clipping & 1.0 \\
DiT/VAE learning rate & \(2\times10^{-4}\) \\
Vision backbone learning rate & \(2\times10^{-5}\) \\
Training steps & 80k \\
Effective batch size & 512 \\
Precision & bfloat16 \\
VAE warmup & 1k steps \\
CFM ramp & 2k steps \\
\(\lambda_{\mathrm{rec}}\) & 0.1 \\
\(\beta_{\mathrm{kl}}\) & \(10^{-4}\) \\
\bottomrule
\end{tabular}
\caption{\textbf{Training hyperparameters.}}
\label{tab:training_hparams}
\vspace{-1em}
\end{table}
Training hyperparameters are listed in Tab.~\ref{tab:training_hparams}. The TactileVAE is trained jointly with the DiT policy using reconstruction and KL losses, while the DiT action head is trained with the CFM loss. We first warm up the autoencoder branch, then gradually ramp the CFM weight to stabilize tactile latent learning before action generation.
\subsubsection{Tactile-Pose Decoder Training}

To train the tactile-pose decoder, we collect a small robot-attached contact dataset for each tool. The sensorized tool is mounted on the robot end-effector and teleoperated to make contact with the environment, producing paired examples of end-effector motion commands and tactile changes. We train a separate conditional flow model to predict auxiliary pose corrections from tactile observations, using the relative pose offsets between the teleoperated target poses and the robot's current end-effector pose as training targets. A learned soft gate further controls how much of each correction is applied to the final action.

The model conditions on the tactile representation described in Sec.~\ref{tact_rep} and predicted end-effector motion. Each tool uses a separate linear projection, allowing tool-specific tactile responses to occupy separate feature spaces. The embedded features are passed through a three-layer MLP with widths $256$-$256$-$128$, producing a conditioning vector $\mathbf{c} \in \mathbb{R}^{128}$. The velocity field network is a three-layer MLP with widths $256$-$256$-$256$. It takes the noisy action chunk $\mathbf{x}_t$, a sinusoidal flow-time embedding, and $\mathbf{c}$, and predicts $\hat{\mathbf{v}}_\theta(\mathbf{x}_t,t,\mathbf{c})$. In parallel with the flow model, a gating head predicts a per-timestep soft gate from the tactile conditioning features. The gating head outputs a logit for each timestep, which is passed through a sigmoid function to obtain $\gamma_k \in (0,1)$.

We supervise the gate using binary labels derived from the absolute tactile responses recorded during demonstrations. For each timestep, we compute a tactile activation score as the maximum absolute response across taxels after subtracting the no-contact baseline. Then for each tool $m$, we set a threshold $\tau_m$ at the 75th percentile of the baseline-subtracted tactile measurement in its training data. The labels are defined as
\[
y_k =
\begin{cases}
1, & c_k > \tau_m,\\
0, & c_k \leq \tau_m.
\end{cases}
\]

The gating head is trained as a binary classifier using binary cross-entropy:
\[
\mathcal{L}_{\mathrm{gate}}
=
-\frac{1}{H}\sum_{k=t}^{t+H-1}
\left[
y_k\log\gamma_k
+
(1-y_k)\log(1-\gamma_k)
\right].
\]

We jointly train the decoder using the conditional flow matching objective and the gate classification loss:
\[
\mathcal{L}_{\mathrm{decoder}}
=
\mathcal{L}_{\mathrm{CFM}}
+
\lambda_{\mathrm{gate}}\mathcal{L}_{\mathrm{gate}}.
\]

During inference, the predicted gate is used directly as a continuous weight for the auxiliary pose correction. This reduces the influence of tactile-driven
corrections during periods of low contact activation while allowing stronger corrections when contact activation is high. We train the model with AdamW using a learning rate of $3\times10^{-4}$, weight decay $10^{-4}$, gradient clipping of $1.0$, batch size $256$, and a $90/10$ train-validation split.

\subsection{Detailed Task Description}
\paragraph{Light Sliding}
The light sliding task requires the robot to press down a sliding module while sliding it along a rail. The rail contains an internal spring-loaded contact mechanism: the circuit is connected only when the slider is pressed downward with sufficient force, and the light turns off if the pressure is released. This task therefore requires the policy to maintain smooth and continuous downward force while simultaneously moving the slider forward along the rail.

\paragraph{Sausage Scoring}
The sausage scoring task requires the robot to use a knife to make a controlled cut about halfway through the sausage before frying, without fully separating it. The main challenge is precise force regulation: insufficient force only scratches the surface, while excessive force cuts through the entire sausage.

\paragraph{Grill Preparation}
The grill preparation task is a long-horizon tool-use sequence involving both vegetable picking and meat flipping. The robot first uses tongs to pick vegetables, such as peppers and mushrooms, and then uses chopsticks to flip a piece of meat. This task requires stable grasping without slipping, effective contact with the pan surface, and coordinated articulated-tool actuation.


\bibliographystyle{ieee/IEEEtran}
\bibliography{ieee/IEEEabrv,bibliography}

\end{document}